\documentclass[acmtog,nonacm]{acmart}
\graphicspath{{figures/}}
\definecolor{RankTint1}{HTML}{709C80}
\definecolor{RankTint2}{HTML}{A3C2AF}
\definecolor{RankTint3}{HTML}{CCDED2}
\DeclareRobustCommand{\ResultRank}[2]{%
  \begingroup\setlength{\fboxsep}{0.5pt}%
  \colorbox{RankTint#1}{\kern0.6pt\vphantom{0\textsuperscript{1}}%
    \ifnum#1=1\relax\textbf{#2}\else#2\fi
    \kern0.4pt\textsuperscript{\sffamily#1}\kern0.6pt}%
  \endgroup}
\newcommand{\RankLegend}{Green shading runs from darkest (first) to lightest (third). Superscripts give the ranks, with ties at the displayed precision.}
\newcommand{\GSIndoor}{\ResultRank{2}{31.02} & \ResultRank{1}{0.923} & 0.246 & \ResultRank{1}{11.28} & \ResultRank{3}{317.1} & 7.94}
\newcommand{\GSOutdoor}{\ResultRank{1}{26.36} & \ResultRank{1}{0.799} & \ResultRank{1}{0.210} & \ResultRank{2}{17.11} & 121.9 & \ResultRank{3}{10.45}}
\newcommand{\GSDB}{\ResultRank{1}{29.62} & \ResultRank{1}{0.900} & \ResultRank{1}{0.323} & \ResultRank{2}{12.39} & 222.5 & 8.39}
\newcommand{\GSTT}{\ResultRank{1}{23.65} & \ResultRank{1}{0.844} & \ResultRank{2}{0.218} & \ResultRank{1}{7.57} & \ResultRank{3}{277.0} & \ResultRank{1}{5.00}}
\newcommand{\GRTIndoor}{29.94 & \ResultRank{3}{0.913} & \ResultRank{3}{0.244} & 51.88 & 75.7 & \ResultRank{1}{2.00}}
\newcommand{\GRTOutdoor}{\ResultRank{2}{25.85} & \ResultRank{2}{0.784} & \ResultRank{2}{0.225} & \ResultRank{3}{35.45} & 66.7 & \ResultRank{2}{8.96}}
\newcommand{\GRTDB}{\ResultRank{2}{29.46} & \ResultRank{2}{0.896} & \ResultRank{2}{0.328} & 30.58 & 120.0 & \ResultRank{1}{3.02}}
\newcommand{\GRTTT}{\ResultRank{3}{22.74} & \ResultRank{2}{0.837} & \ResultRank{1}{0.209} & \ResultRank{3}{22.65} & 105.4 & \ResultRank{2}{5.05}}
\newcommand{\RadIndoor}{30.64 & 0.900 & 0.265 & 46.07 & 279.0 & 5.86}
\newcommand{\RadOutdoor}{25.38 & 0.730 & 0.299 & 86.67 & \ResultRank{3}{327.0} & 11.73}
\newcommand{\RadDB}{\ResultRank{3}{28.89} & \ResultRank{3}{0.880} & 0.358 & 61.39 & \ResultRank{3}{444.0} & 8.90}
\newcommand{\RadTT}{\multicolumn{6}{c}{\emph{Train reconstruction unavailable}}}
\newcommand{\VTIndoor}{\ResultRank{1}{31.29} & 0.912 & \ResultRank{1}{0.220} & 41.75 & \ResultRank{2}{507.7} & 17.53}
\newcommand{\VTOutdoor}{\ResultRank{3}{25.76} & \ResultRank{3}{0.758} & \ResultRank{3}{0.251} & 45.72 & \ResultRank{2}{633.4} & 17.53}
\newcommand{\VTDB}{26.77 & 0.857 & \ResultRank{3}{0.355} & 36.16 & \ResultRank{2}{1043.6} & 17.53}
\newcommand{\VTTT}{\ResultRank{2}{22.83} & 0.811 & 0.238 & 47.00 & \ResultRank{2}{666.5} & 17.53}
\newcommand{\PFIndoor}{30.81 & 0.904 & 0.255 & \ResultRank{3}{28.13} & 143.1 & \ResultRank{3}{5.21}}
\newcommand{\PFOutdoor}{25.26 & 0.722 & 0.286 & 37.77 & 129.6 & 12.21}
\newcommand{\PFDB}{28.29 & 0.862 & 0.393 & \ResultRank{3}{21.14} & 367.7 & \ResultRank{3}{5.17}}
\newcommand{\PFTT}{22.26 & 0.766 & 0.293 & 45.75 & 109.8 & 12.23}
\newcommand{\FVIndoor}{\ResultRank{3}{30.86} & \ResultRank{2}{0.916} & \ResultRank{2}{0.235} & \ResultRank{2}{11.76} & \ResultRank{1}{760.3} & \ResultRank{2}{3.50}}
\newcommand{\FVOutdoor}{25.08 & 0.743 & 0.267 & \ResultRank{1}{11.00} & \ResultRank{1}{764.0} & \ResultRank{1}{8.13}}
\newcommand{\FVDB}{28.20 & 0.874 & 0.368 & \ResultRank{1}{7.23} & \ResultRank{1}{1729.2} & \ResultRank{2}{3.47}}
\newcommand{\FVTT}{22.33 & \ResultRank{3}{0.819} & \ResultRank{3}{0.226} & \ResultRank{2}{18.35} & \ResultRank{1}{791.6} & \ResultRank{3}{8.20}}
\newcommand{\RadiantTrainNote}{Radiant Foam completed Truck, but repeated Train runs ended during Delaunay triangulation before producing a final checkpoint.}

\newcommand{\BenchmarkAbstract}{Across 11 scenes on one RTX PRO 6000 Blackwell, FlashVoro averages 11.93 minutes to train and 943 frames/s. VoroTracing takes $3.59\times$ as long to train and released Power Foam takes $2.74\times$ as long. FlashVoro renders at $1.41\times$ and $5.41\times$ their native frame rates, respectively. Mean held-out LPIPS is 0.266 for FlashVoro, 0.256 for VoroTracing, and 0.295 for Power Foam.}
\newcommand{\NineSceneRanking}[1]{FlashVoro completes training sooner and renders at a higher native frame rate than Radiant Foam, VoroTracing#1, and released Power Foam on each of the nine Mip-NeRF 360 and Deep Blending scenes.}

\newcommand{\SevenSceneTraining}{Across the seven Mip-NeRF 360 scenes, the full training command averages 11.44 minutes for FlashVoro and 32.26 for released Power Foam ($2.82\times$). 3DGS and VoroTracing average 13.78 and 43.45 minutes on the same scenes.}
\newcommand{\SevenSceneRendering}{On Mip-NeRF 360, FlashVoro averages 761.9 FPS and released Power Foam averages 137.3 FPS ($5.55\times$). VoroTracing averages 561.6 FPS with its native precomputed-ray benchmark, and 3DGS averages 233.5 FPS with its rasterizer and preloaded cameras. The work included in a frame therefore differs by method. FlashVoro averages 28.38\,dB PSNR, 0.842 SSIM, and 0.249 LPIPS, compared with 28.43\,dB, 0.826, and 0.268 for released Power Foam. On the same seven scenes, 3DGRT takes 44.84 minutes to train per scene and renders at 71.9 FPS, with mean LPIPS 0.236.}

\begin{document}
\title[FlashVoro]{FlashVoro: Efficient Training and Inference for Power Foam}
\author{Tianyu Xiong}
\affiliation{
  \department{School of Computer Science}
  \institution{Northwestern Polytechnical University}
  \city{Xi'an}
  \country{China}}
\author{Rui Li}
\affiliation{
  \department{CEMSE}
  \institution{King Abdullah University of Science and Technology}
  \city{Thuwal}
  \country{Saudi Arabia}}
\email{ruili@mail.nwpu.edu.cn}
\author{Jiaqi Yang}
\affiliation{
  \department{School of Computer Science}
  \institution{Northwestern Polytechnical University}
  \city{Xi'an}
  \country{China}}

\begin{abstract}
Power Foam trains by rasterizing textured power cells and renders novel views by tracing their faces. During training, FlashVoro differentiates appearance in the stored texture layout and sums geometry gradients across the sites of each cell. In late-training checkpoint replays, the largest scene peak in live PyTorch allocation is about one third lower for FlashVoro than for released Power Foam in each of four dataset groups. The process can still use more GPU memory over a full training run. At inference, FlashVoro fetches a neighbor only after choosing an exit face. An RTX query starts this walk at the first eligible support sphere. With the marcher fixed, sphere entry reduces mean tracing time from 1.627 to 1.254\,ms on Kitchen and Garden. \BenchmarkAbstract{} The code and results are available at \url{https://six-bit-tx.github.io/FlashVoro/}.
\end{abstract}

\begin{teaserfigure}
\centering\includegraphics[width=\textwidth]{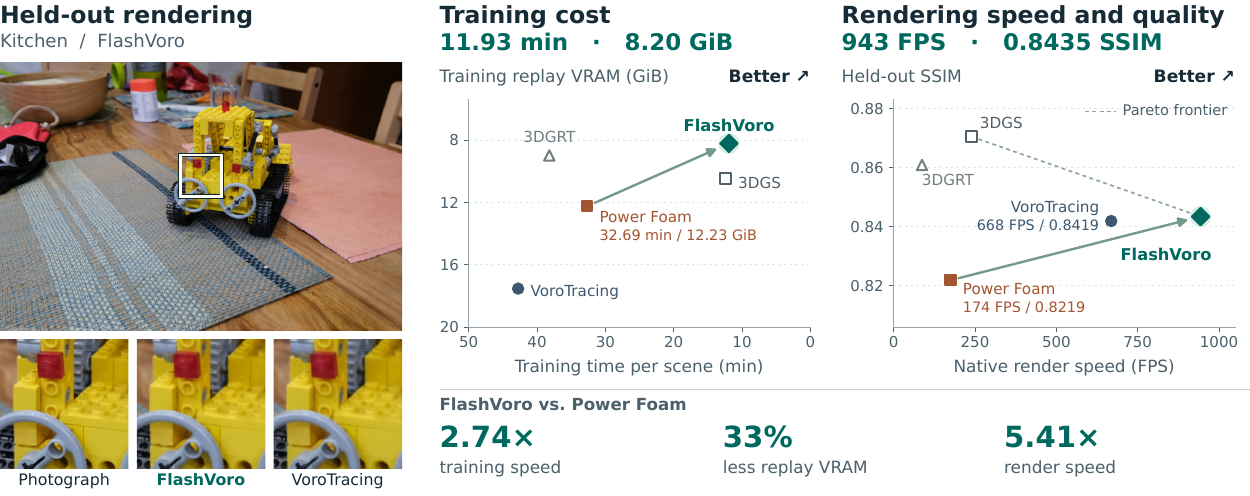}
\caption{A held-out Kitchen view and matched crops (left). FlashVoro renders at $1.41\times$ VoroTracing's frame rate with comparable SSIM (0.8435 vs.\ 0.8419). The plots average training time, native FPS and SSIM over 11 scenes for the five methods with complete results. VRAM is the largest scene peak in live PyTorch allocation over 100 training updates replayed from each final checkpoint.}
\Description{A FlashVoro rendering of a toy bulldozer is followed by the same crop from the photograph, FlashVoro and VoroTracing. In both plots, better results lie toward the upper right. Arrows connect Power Foam to FlashVoro. The training plot shows lower training time and lower replay VRAM for FlashVoro. The rendering frontier connects 3DGS, which has the highest mean SSIM, and FlashVoro, which has the highest mean FPS.}
\label{fig:pareto}
\end{teaserfigure}
\maketitle

\section{Introduction}
Power Foam fits a scene by projecting textured cells into image tiles. Once the scene is fitted, a ray tracer can render new views by crossing the faces shared by adjacent cells~\cite{PowerFoam}. Training repeatedly prepares millions of texture sites for the rasterizer. Rendering a new view can spend time crossing empty cells before reaching the first visible surface.

Light fields interpolate recorded rays~\cite{LightField,Lumigraph}, while NeRF samples a learned field along each ray~\cite{NeRF}. Explicit representations can project Gaussian footprints~\cite{Gaussians} or integrate over Voronoi cells~\cite{RadiantFoam}. Power Foam supports both rasterization and interval traversal because each generator, with a center and radius, defines a power cell clipped to a support sphere. Pairwise power distances determine the shared faces~\cite{PowerDiagrams}. The clipped cell contains a displaced surface with view-dependent appearance. FlashVoro uses the existing cells and their neighbors to accelerate both operations.

The released Garden checkpoint has 1.2 million cells, each with eight texture sites and eight directional lobes per site. For every training view, the released code normalizes the lobe axes and rearranges the appearance parameters of 9.6 million sites. In the backward pass, the lobes at one site share an incoming RGB gradient, but each lobe needs its own axis and color gradients. FlashVoro computes these directly in the stored layout. A second kernel sums the contributions from all sites in a cell to its shared geometry parameters. The rasterizer still differentiates visibility and compositing.

At inference, Power Foam already stores enough geometry to skip the walk from the camera to the first eligible support sphere. For a ray starting outside all eligible spheres, the generator of the first sphere hit minimizes power distance at the hit point among the eligible generators (Section~\ref{sec:inference}). One RTX closest-hit query returns this generator, and the marcher then follows the cell faces. A sphere excluded by the density or near-camera rule can still own the hit point in the full diagram. We measure how often this changes the rendered color.

Our contributions are threefold:
\begin{enumerate}
\item \textbf{Fused appearance and geometry kernels for training.} We differentiate view-dependent appearance directly in the stored parameter layout and accumulate geometry derivatives across the sites of each cell. On a fixed Garden view, these kernels reduce the full backward pass from 51.86 to 15.01\,ms ($3.45\times$).
\item \textbf{RTX ray--sphere intersection for power-cell traversal.} We use a single OptiX closest-hit query on support spheres for each primary ray to initialize a local walk. Across Kitchen and Garden, sphere entry reduces visits from 33.91 to 14.92 cells per ray and tracing time by 22.9\% with the same marcher.
\item \textbf{End-to-end training and rendering speed.} \NineSceneRanking{~\cite{VoroTracing}} Table~\ref{tab:overall} compares complete training schedules and native renderers. Table~\ref{tab:ablation} isolates the effect of the training kernels at a common update budget.
\end{enumerate}

\section{Background and Related Work}
\paragraph{Voronoi and power cells.}
Radiant Foam learns densities and directional colors on Voronoi cells and traverses their faces in depth order~\cite{RadiantFoam}. VoroTracing concentrates opacity near surfaces and improves walk locality with Morton ordering and ray tiling~\cite{VoroTracing}. Power Foam clips each weighted cell to a support sphere and textures a displaced surface inside it~\cite{PowerFoam}. Paragram accelerates construction of the underlying diagram~\cite{Paragram}. Our fixed-topology tests ask what it costs to differentiate and traverse cells once their neighbors are known. Earlier representations assign a network to each Voronoi region~\cite{DeRF}, interpolate features in tetrahedra~\cite{TetraNeRF}, or use tetrahedral faces for both rasterization and tracing~\cite{RadianceMeshes}.

\paragraph{Radiance fields and splats.}
NeRF evaluates a network along each ray~\cite{NeRF}. Baking radiance and opacity into an octree or sparse grid reduces the work per sample~\cite{PlenOctrees,SNeRG}. Other methods learn voxel grids directly~\cite{DVGO,Plenoxels}, factorize the field~\cite{TensoRF}, or interpolate features from hash tables~\cite{InstantNGP}. Both field sampling~\cite{MipNeRF,ZipNeRF} and splat filtering~\cite{SurfaceSplatting,MipSplatting} account for pixel footprints. In 3DGS, a tile rasterizer blends projected Gaussians in depth order~\cite{Gaussians}. StopThePop refines that ordering within tiles~\cite{StopThePop}, while Textured Gaussians let color or opacity vary across a footprint~\cite{TexturedGaussians}.

\paragraph{Differentiating the renderer.}
Differentiable rasterizers provide specialized derivatives for rasterization and texture filtering~\cite{Nvdiffrast}, while Dr.Jit and Slang.D compile derivatives of rendering programs~\cite{DrJit,SlangD}. Path replay backpropagation recovers intermediate values by retracing light paths~\cite{PathReplay}. FlashAttention recomputes attention scores on chip to reduce memory traffic~\cite{FlashAttention}. In Power Foam, the directional lobes at one texture site receive a common upstream RGB gradient, and all sites in a cell share a geometric frame. Our Triton kernels~\cite{Triton} use this structure to recompute the directional weights per site and sum geometry gradients per cell. We compare against the same derivatives compiled with TorchInductor~\cite{TorchInductor}.

\paragraph{Ray tracing and cell entry.}
3DGRT traces bounding meshes to collect hits on overlapping Gaussians~\cite{GaussianRT}. EVER integrates density between ellipsoid entry and exit events~\cite{EVER}, and 3DGUT supports both splatting and tracing secondary rays~\cite{GaussianUT}. In a cell partition, a ray can follow face adjacency once its first cell is known~\cite{TetRayCasting}. Hardware ray tracing supports point location and empty-space skipping in unstructured volumes~\cite{RTXPointLocation,SpaceSkipping}. \citet{Shell} start an interior march by tracing the boundary of a tetrahedral mesh. FlashVoro queries the existing support spheres with OptiX~\cite{Optix} to obtain a candidate starting cell for an exterior ray (Section~\ref{sec:inference}). The subsequent walk follows cell faces, where neighboring rays can diverge~\cite{GPUTraversal}.

\section{Training directly in parameter layout}
\label{sec:training}
\begin{figure*}[t]
\centering\includegraphics[width=\textwidth]{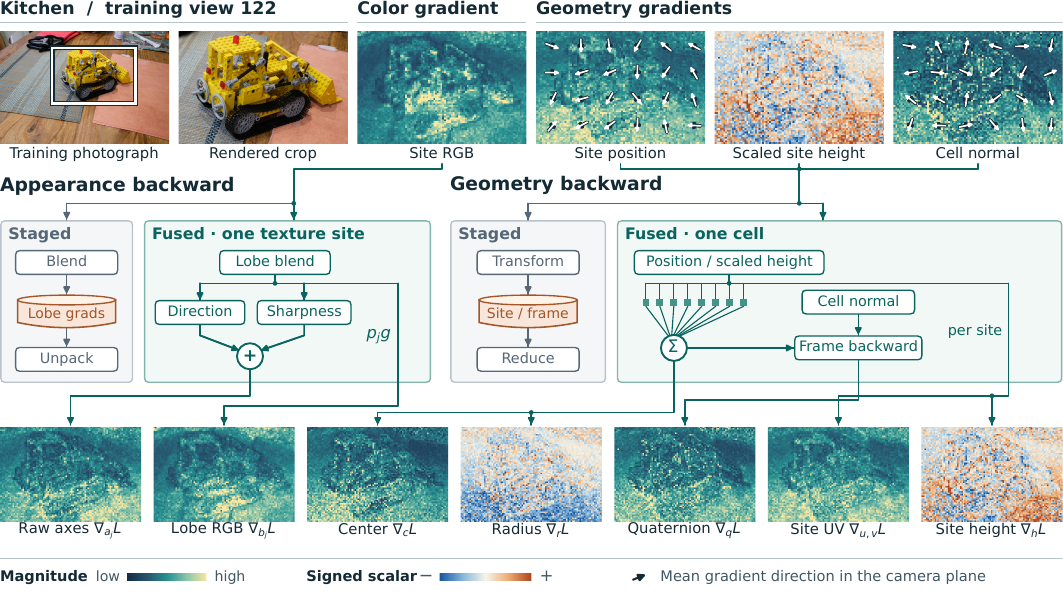}
\caption{One backward pass on a full Kitchen training view. All maps show the boxed crop. Amber cylinders mark the intermediate gradients that the staged kernels write to device memory and read back. Teal arrows trace the fused kernels from the rasterizer gradients above to the measured parameter gradients below. The $+$ combines two derivatives for one lobe axis. The $\Sigma$ sums site contributions to shared cell parameters. Each $8\!\times\!8$-pixel bin averages signed scalars or vector norms over projected sites or cells with nonzero gradients. The lobe maps use a joint norm over eight lobes. Each map uses a square-root scale clipped at its own 98th percentile of absolute bin values.}
\Description{Above the flow diagram, a photograph, a rendered crop and four gradient maps show the same toy bulldozer. White arrows in the position and normal maps indicate gradient direction in the camera plane. The two staged paths store intermediate arrays. In fused appearance, direction and sharpness derivatives meet at a plus sign leading to the raw-axis map. A separate path leads to lobe RGB. In fused geometry, eight site contributions feed a sum leading to center and radius. The summed frame terms and cell normal feed the quaternion derivative. Site UV and height take a direct path.}
\label{fig:backward}
\end{figure*}

Let $N$ denote the number of cells, $T$ the number of spatial texture sites per cell, and $D$ the number of directional lobes per site. The Garden model uses $(N,T,D)=(1.2\,\text{M},8,8)$, giving 76.8 million three-component axes and as many RGB triples. Even with the overlap graph available, the released operator normalizes and repacks these parameters for each camera before rasterization. Figure~\ref{fig:backward} shows the intermediate arrays that our backward kernels avoid writing.

\paragraph{Appearance.}
For a texture site viewed from direction $v$, lobe $j$ stores a raw axis $a_j$ and RGB value $b_j$. The axis determines both the sharpness $s_j=\|a_j\|$ and the unit direction $u_j=a_j/s_j$. For nondegenerate directions, Power Foam evaluates
\begin{equation}
 w_j=\exp(-s_j\|v-u_j\|),\qquad
 \bar b=\frac{\sum_j w_j b_j}{\sum_j w_j}.
\end{equation}
A bias and a channel-wise clamp produce the site color. The released operator separately normalizes the axes and packs $(u_j,b_j,s_j)$ in direction-major order. When both site and direction dimensions require a transpose, this sequence includes three layout conversions before shading.

Our kernel assigns a row of GPU lanes to the $D$ lobes of one site in the stored layout. The forward pass saves the RGB result and the sum of weights. The backward pass recomputes the weights from the raw axes. Let $g$ be the incoming RGB gradient with clamped channels set to zero. For normalized weight $p_j=w_j/\sum_k w_k$, the lobe color derivative is $p_jg$ and the log-weight derivative is $p_j\,g^\top(b_j-\bar b)$. The kernel sums the direction and sharpness contributions to each raw-axis gradient and writes it in optimizer layout. It retains the released rule that drops lobe terms with $p_j<10^{-3}$, skips sites outside the field of view or with zero incoming gradient, and holds the camera-to-site direction fixed when differentiating appearance.

\paragraph{Geometry.}
Let $c,r,q$ be the center, positive radius, and quaternion of a cell. Its normalized frame gives two tangent vectors $t,b$ and a normal $n$. Site coordinates $(u_i,v_i)$ and displacement $h_i$ yield the world position $x_i=c+r(u_it+v_ib)$ and scaled height $r h_i$. The rasterizer returns derivatives of the training loss $L$ with respect to the site positions, scaled heights, and cell normal. Writing $g_i=\partial L/\partial x_i$ and $e_i=\partial L/\partial(r h_i)$, the contribution to $\partial L/\partial r$ is
\begin{equation}
   \sum_{i=1}^{T}\left[g_i^\top(u_i t+v_i b)+e_i h_i\right].
\end{equation}
The geometry kernel assigns this sum to the lanes processing one cell. They reuse its quaternion frame to accumulate center, radius, and rotation gradients across sites. The coordinate and displacement gradients go directly to their respective sites. The geometry kernel handles the rasterizer's derivatives for world positions and normals, which determine its integration intervals, while the appearance kernel handles site RGB gradients.

\paragraph{Fixed-workload measurements.}
We replay the released Garden checkpoint on training camera 80, using the same loss, native tile binning, and upstream image supervision in both implementations. Four alternating measurements per implementation follow warmup. The four-site variant slices the same checkpoint. At eight sites, median forward-plus-loss time falls from 18.02 to 7.02\,ms and full backward time from 51.86 to 15.01\,ms ($3.45\times$). At four sites, the corresponding times fall from 11.53 to 5.86\,ms and from 30.22 to 11.22\,ms. At eight sites the median increase in live PyTorch allocation above the start of the pass fell from 6.94 to 2.52\,GB. The scalar losses matched, the largest image-channel difference was below $3\cdot10^{-7}$, and the largest per-parameter relative gradient $\ell_2$ difference at eight sites was $1.68\cdot10^{-5}$.

Standalone backward tests at 1.2 million cells and eight sites reduce appearance from 34.73 to 2.92\,ms on Garden parameters and geometry from 2.85 to 0.30\,ms on synthetic parameters. Both use generated incoming adjoints. These tests identify the larger absolute opportunity in appearance. Their input distributions differ from the full training loss, so the two savings cannot be added to predict the full backward saving.

\paragraph{Kernel and layout ablations.}
Panel A of Table~\ref{tab:ablation} applies the same image loss and Adam update to four training views per scene. All variants start each trial from the same parameters and optimizer state within that scene. Moving the compiled implementation from packed inputs to the parameter layout reduces mean step time from 54.76 to 38.12\,ms across Kitchen and Garden. From that baseline, our geometry kernel alone saves 0.28\,ms and our appearance kernel alone saves 6.50\,ms. Together they bring the step to 31.31\,ms. Calibrated GPU telemetry estimates 28.43\,GB of DRAM reads and writes per step for the compiled native-layout baseline and 17.02\,GB with both kernels. These comparisons hold the graph fixed and cover the optimizer update as well as differentiation.

\paragraph{Gradient agreement at a fixed checkpoint.}
On Kitchen camera 122 (499,999 cells), our kernels and the same formulas compiled with PyTorch Inductor gave identical scalar losses. The RGB root-mean-square difference was $2.00\cdot10^{-6}$, but one tile stopped at a different candidate and the relative radius-gradient error $\|\Delta\nabla_r L\|_2/\|\nabla_r L\|_2$ reached 1.19\%. Replacing only the compiled geometry kernel with ours reduced this error to $2.28\cdot10^{-6}$. Replacing only appearance left it at 1.19\%. In the compiled geometry kernel we then matched the reference order of the three- and four-component norm reductions, used rounded FP32 divisions and square roots, and disabled contraction. All cell normals, world sites, and scaled heights matched our kernel bitwise, all tile stopping counts agreed, and relative radius-gradient error fell to $2.29\cdot10^{-6}$. This intervention traces the discrepancy on this view to geometry arithmetic. It leaves open which faces account for the gradient changes. We exclude shared-device timings from this numerical comparison.
\section{Ray entry and compact appearance}
\label{sec:inference}
\begin{figure*}[t]
\centering\includegraphics[width=\textwidth]{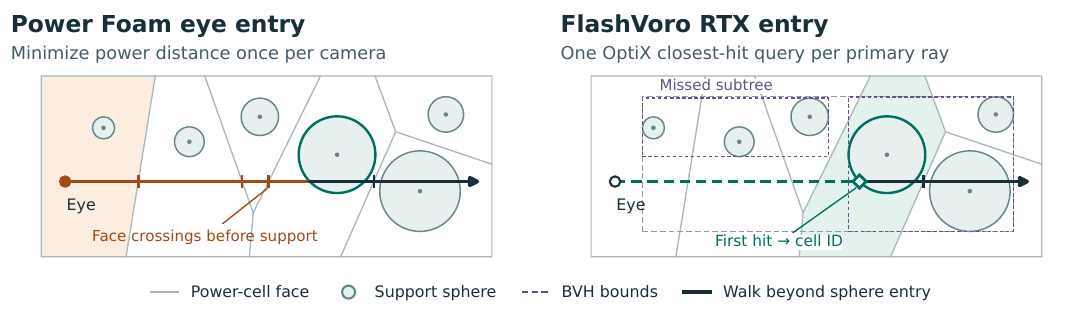}
\caption{Two starting cells for the same exterior ray. Left, Power Foam selects the cell of minimum power distance at the eye (orange) and walks across three faces before the ray reaches a support sphere. Right, an OptiX closest-hit query skips a subtree whose bounds miss the ray. The first eligible sphere supplies the starting cell (green). The marcher computes that cell's interval from the original ray and follows exit faces from there. Circles show a planar slice of the spheres. The BVH bounds are schematic.}
\Description{Two views of the same horizontal ray through six support spheres and their power cells. On the left the ray begins in the eye cell and crosses three faces before its first sphere intersection. On the right a dashed ray reaches the first eligible sphere directly. A bounding box containing three spheres sits entirely above the ray. The highlighted hit cell starts the subsequent face walk.}
\label{fig:ray-entry}
\end{figure*}
\paragraph{A sphere query for a bounded power cell.}
For cell $i$ with center $c_i$ and radius $r_i$, define the power distance $\pi_i(x)=\|x-c_i\|^2-r_i^2$ and the support ball $B_i=\{x:\pi_i(x)\leq0\}$. Its closed power cell consists of points where $\pi_i$ is minimal among the cell generators. At the camera origin $o$, the released renderer minimizes $\pi_i(o)$ once over all generators. Every primary ray starts in that eye cell and follows bisectors, so several cell visits can precede the first nonempty density interval (Figure~\ref{fig:ray-entry}).

Consider a ray whose origin is strictly outside every ball in a finite collection. Let $p$ be its first intersection with their union. For any ball $i$ hit at $p$, $\pi_i(p)=0$. Every other ball $j$ has $\pi_j(p)\geq0$, since strict inclusion of $p$ in its interior would imply an earlier intersection. Thus $i$ minimizes power distance at $p$ among the balls in this collection. Tied spheres can share ownership of the boundary point. A tangent contact establishes ownership there but need not yield an interval of positive length.

We build an OptiX bounding volume hierarchy (BVH) over eligible support spheres and issue one closest-hit query per primary ray. The returned primitive ID maps to an index in the cell adjacency graph. For a visited cell, the integration kernel clips the ray against its bisector half-spaces, remembers the neighbor defining the exit, and intersects the resulting interval with the support sphere and learned surface. It integrates the surviving interval and advances to the exit neighbor until transmittance drops below the termination threshold or the walk exits the graph. A miss returns background. BVH construction and preparation of per-face data are amortized over cameras.

The proof applies to the spheres eligible for a given ray. The BVH omits cells with density below $10^{-3}$, and the hit program ignores spheres for which $\|o-c_i\|^2<16r_i^2$. An excluded cell can still constrain a face in the traversal graph or have smaller power distance at the hit. The eligible sphere can therefore supply a different starting cell from the full diagram's owner at that point. Below we measure how often this occurs and how much the resulting images change, including when the camera moves inside a support sphere.

\paragraph{The fixed-eye traversal.}
The released Warp renderer assembles its sphere, normal and texture arrays for each view. At each visited cell it reads a plane and neighbor ID for every face, clips the support interval, and interpolates height and color before testing whether the displaced surface leaves a positive interval. We pack static geometry once, removing repeated directed edges while preserving their first occurrence and plane. This removes 30.5\% of the directed entries in both Kitchen and Garden. The marcher scans the remaining planes, retains the index of the nearest exit face, and fetches just its neighbor. It evaluates the height to clip the interval and fetches RGB only if that interval contributes.

A packed FP16 face can reverse or lose an exit at grazing incidence. For a fixed ray its successor depends only on the current cell, so revisiting a cell implies a cycle. The marcher compares against one saved cell, updating that anchor after $1,2,4,\ldots$ visits between updates. On a repeated anchor or zero projected normal it discards the provisional color and opacity and starts again from the original seed. Recovery forms normals from FP32 centers and admits an exit only when $d\cdot c_j>d\cdot c_i$, evaluated in FP64 for ray direction $d$. Strict increase excludes cycles. Just two of 82.8 million primary rays required recovery at eye entry in the Kitchen and Garden GPU sweeps (one at sphere entry).

\paragraph{Fixed-eye timing and work per ray.}
Holding the eye cell fixed, mean GPU trace-path time falls from 5.541 to 1.627\,ms (Table~\ref{tab:ablation}B). This reduction includes moving per-view geometry assembly out of the rendering loop. For 8,192 sampled pixels in each of the 59 held-out views, we counted operations in the released Warp loop and a CPU translation of our loop on identical rays. Both visited 33.92 cells and integrated 7.30 intervals per ray (equal scene weights). Neighbor-ID requests fell from 942 to 34 per ray and eight-site RGB evaluations from 10.20 to 7.30. Height evaluations barely changed (10.20 to 10.18). A separate fixed-eye replay on eight Garden cameras at an earlier checkpoint isolates successive implementation changes. The released Warp path took 6.065\,ms, the prepacked Warp walk 1.882\,ms, fast arithmetic 1.648\,ms, and the fused native eye walk 1.492\,ms. Most of the reduction in this replay preceded the change of backend.

\paragraph{Ray entry and shading.}
Changing only the starting cell, from the eye cell to the first eligible sphere hit, saves a further 0.373\,ms in mean trace time and reduces visits from 33.91 to 14.92 per ray. All 59 held-out views were faster (16--29\% lower trace time on Kitchen, 19--27\% on Garden). With precomputed eye seeds for the control and the RTX query included for sphere entry, mean frame time falls from 2.079 to 1.708\,ms. Frustum culling and packed directional appearance together bring frame time to 1.447\,ms. Each lobe stores three signed direction bytes, three signed color bytes and a two-byte sharpness, with one FP16 color scale per site. At eight lobes this reduces directional storage from 112 to 66 bytes per site (41\%). Sorting cells in Morton order and remapping their neighbor and texture indices then brings frame time to 1.342\,ms.

\paragraph{When the sphere hit has the wrong owner.}
We sampled 2,048 pixels without replacement in every held-out Kitchen and Garden view. At 8,068/71,674 first eligible hits in Kitchen and 913/49,152 in Garden, an excluded ball had strictly smaller power distance than the hit sphere. To measure the image effect, we rendered the same rays twice on the CPU using the deployed clipping, shading and termination rules, once from the exact eye cell and once from the sphere hit. The sphere replay matched the archived GPU images to a mean absolute channel error of 0.26 and 0.30 levels on an 8-bit scale in Kitchen and Garden. Although the initial owner can differ, just two of 120,832 sampled rays changed by more than 0.1 in any RGB channel between the CPU renders on a unit scale (maximum 0.139).

For a close-camera stress test we moved each eye inside the first eligible sphere along its central ray, halfway from entry to closest approach, preserving the orientation and sampled pixels. Now 73,081 of 120,832 hits had a different full-diagram owner, and 34 rays changed by more than 0.1 (maximum 0.309). Thirty of those 34 had an ownership mismatch. These are paired rendering differences on constructed views without reference photographs. For close inspection requiring the eye-start result, the renderer can use the minimum-power cell once per camera and omit the sphere query. On the stress views this costs 19.27 rather than 13.40 visits per ray. On the ordinary GPU views it costs an additional 0.371\,ms per frame.
\section{End-to-end evaluation}
\subsection{Quantitative evaluation}
\begin{table*}[t]
\caption{Held-out quality, training time (minutes), rendering throughput (FPS), and VRAM (GiB) on one RTX PRO 6000 Blackwell. VRAM is peak live PyTorch tensor memory over 100 training updates replayed from the final checkpoint after 20 warm-up updates. We report the largest scene peak in each group and the arithmetic scene mean for the other columns. Each metric is ranked within its dataset group. \RankLegend{} \RadiantTrainNote{}}
\label{tab:overall}
\centering\footnotesize
\setlength{\tabcolsep}{3pt}
\newcommand{\MetricHeads}{PSNR$\uparrow$ & SSIM$\uparrow$ & LPIPS$\downarrow$ & Train$\downarrow$ & FPS$\uparrow$ & VRAM$\downarrow$}
\newcommand{\GroupHeads}[2]{& \multicolumn{6}{c}{\textbf{#1}} & \multicolumn{6}{c}{\textbf{#2}}\\
\cmidrule(lr){2-7}\cmidrule(l){8-13}Method & \MetricHeads & \MetricHeads\\\midrule}
\begin{tabular*}{\textwidth}{@{\extracolsep{\fill}}l*{12}{r}@{}}
\toprule
\GroupHeads{Mip-NeRF 360 Indoor}{Mip-NeRF 360 Outdoor}
3DGS & \GSIndoor & \GSOutdoor\\
3DGRT & \GRTIndoor & \GRTOutdoor\\
Radiant Foam & \RadIndoor & \RadOutdoor\\
VoroTracing & \VTIndoor & \VTOutdoor\\
Power Foam (RT) & \PFIndoor & \PFOutdoor\\
\textbf{FlashVoro (Ours)} & \FVIndoor & \FVOutdoor\\
\midrule
\GroupHeads{Deep Blending}{Tanks and Temples}
3DGS & \GSDB & \GSTT\\
3DGRT & \GRTDB & \GRTTT\\
Radiant Foam & \RadDB & \RadTT\\
VoroTracing & \VTDB & \VTTT\\
Power Foam (RT) & \PFDB & \PFTT\\
\textbf{FlashVoro (Ours)} & \FVDB & \FVTT\\
\bottomrule
\end{tabular*}
\end{table*}

\paragraph{Protocol.}
We use the seven public Mip-NeRF 360 scenes~\cite{Mip360}, DrJohnson and Playroom from Deep Blending~\cite{DeepBlending}, and Train and Truck from Tanks and Temples~\cite{Knapitsch2017}. All runs use one NVIDIA RTX PRO 6000 Blackwell Workstation Edition GPU. We hold out every eighth sorted COLMAP image. We downsample Mip-NeRF 360 outdoor images by four and indoor images by two, and use the distributed resolution for the other datasets. Train has 38 held-out views at $980\times545$ pixels and Truck has 32 at $979\times546$. For each image we average PSNR across RGB channels and compute Gaussian-window SSIM~\cite{SSIM} and VGG LPIPS~\cite{LPIPS}. We average over views within each scene and weight scenes equally within each group.

Radiant Foam and VoroTracing use 20,000 updates. Released Power Foam uses 30,000, as do 3DGS with dense Adam and 3D Gaussian Ray Tracing (3DGRT)~\cite{GaussianRT} with NVIDIA's COLMAP preset. The latter uses OptiX to trace Gaussian particles during fitting and rendering. FlashVoro uses 24,000 updates, grows the model between updates 800 and 18,000, uses fused Adam and spatial SSIM, suppresses periodic validation, and exports binary PLY. Table~\ref{tab:overall} times each full training command. We also time both Power Foam variants through model export, before final held-out scoring. We use each method's resulting checkpoint to measure quality and rendering speed. The methods differ in initialization and appearance model.

\begin{table*}[t]
\centering\footnotesize
\caption{Ablations on one RTX PRO 6000 Blackwell. A holds training topology fixed. B changes the renderer on the same checkpoints. C crosses kernels with training schedules. K, G, and P denote Kitchen, Garden, and Playroom. Scene means weight scenes equally. \RankLegend{} Slash-separated times are ranked within each scene.}
\label{tab:ablation}
\begin{minipage}{\textwidth}\footnotesize
\textbf{A. Training kernels on a fixed checkpoint}\par\smallskip
\begin{tabular*}{\linewidth}{@{}l@{\extracolsep{\fill}}rrrrr@{}}
\toprule
Training kernels & Prep. bwd K/G & Forward + loss & Backward & Step & Est. DRAM I/O (GB/step) \\
\midrule
Released kernels & 9.388 / 9.359 & 14.47 & 41.06 & 63.48 & 63.54 \\
Compiled, packed inputs & 5.799 / 5.789 & 15.82 & 30.96 & 54.76 & 43.23 \\
Compiled, native layout & 2.999 / 3.001 & 7.56 & 22.61 & 38.12 & 28.43 \\
Native + geometry kernel & \ResultRank{3}{2.843} / \ResultRank{3}{2.843} & \ResultRank{3}{7.44} & \ResultRank{3}{22.46} & \ResultRank{3}{37.84} & \ResultRank{3}{27.91} \\
Native + appearance kernel & \ResultRank{2}{0.995} / \ResultRank{2}{0.975} & \ResultRank{2}{6.91} & \ResultRank{2}{16.75} & \ResultRank{2}{31.62} & \ResultRank{2}{17.16} \\
Native + both kernels & \ResultRank{1}{0.819} / \ResultRank{1}{0.805} & \ResultRank{1}{6.79} & \ResultRank{1}{16.56} & \ResultRank{1}{31.31} & \ResultRank{1}{17.02} \\
\bottomrule
\end{tabular*}
\smallskip\par Times in milliseconds. Preparation backward uses 300k cells, eight sites, eight lobes, and synthetic adjoints. Full steps use fixed topology, spatial SSIM loss terms, and a common fused Adam. We average per-camera medians over four views per scene and seven trials per view. The released arm exceeded the RGB tolerance on one Kitchen view (maximum difference 0.00015 on a unit scale, tolerance 0.00010). All tile stopping counts agreed. Calibrated NVML GPM estimates DRAM I/O over three windows of 100 updates.
\medskip\par\textbf{B. Rendering from the same scene}\par\smallskip
\begin{tabular*}{\linewidth}{@{}l@{\extracolsep{\fill}}rrrr@{}}
\toprule
Renderer & Cells/ray & Trace (ms) & Frame (ms) & $\Delta$LPIPS \\
\midrule
Released eye-start renderer & 33.91 & 5.541 & 6.001 & reference \\
Eye start + corrected local walk & 33.91 & 1.627 & 2.079 & +0.000029 \\
RTX sphere start + same walk & \ResultRank{1}{14.92} & \ResultRank{3}{1.254} & \ResultRank{3}{1.708} & \ResultRank{1}{-0.000070} \\
\quad + packed shading and frustum culling & \ResultRank{1}{14.92} & \ResultRank{2}{1.234} & \ResultRank{2}{1.447} & \ResultRank{2}{-0.000015} \\
\quad + Morton ordering & \ResultRank{1}{14.92} & \ResultRank{1}{1.133} & \ResultRank{1}{1.342} & \ResultRank{2}{-0.000015} \\
\bottomrule
\end{tabular*}
\smallskip\par Kitchen and Garden have 35 and 24 held-out views. Five timed sweeps share the same cameras per scene. Released trace time includes per-view geometry assembly. Other rows reuse prepared geometry. RTX query time is included and eye seeds are precomputed. Frame includes shading and output copy. Positive $\Delta$LPIPS indicates higher error than the released renderer.
\medskip\par\textbf{C. Training schedule and time to a common quality}\par\smallskip
\begin{tabular*}{\linewidth}{@{}ll@{\extracolsep{\fill}}rrrr@{}}
\toprule
Kernels & Schedule & Train to export (min) & Min to target (K/G/P) & Reached & Test LPIPS \\
\midrule
Released & Released, 30k & 19.25 & 9.41 / 9.53 / 5.58 & \ResultRank{1}{3/3} & \ResultRank{3}{0.245} \\
Fused & Released, 30k & \ResultRank{2}{12.09} & \ResultRank{3}{7.40} / \ResultRank{3}{5.61} / \ResultRank{3}{3.71} & \ResultRank{1}{3/3} & \ResultRank{3}{0.245} \\
Released & FlashVoro, 24k & \ResultRank{3}{15.52} & \ResultRank{2}{5.96} / \ResultRank{2}{5.58} / \ResultRank{2}{3.46} & \ResultRank{1}{3/3} & \ResultRank{1}{0.224} \\
Fused & FlashVoro, 24k & \ResultRank{1}{9.45} & \ResultRank{1}{4.71} / \ResultRank{1}{3.09} / \ResultRank{1}{2.35} & \ResultRank{1}{3/3} & \ResultRank{1}{0.224} \\
\bottomrule
\end{tabular*}
\smallskip\par One paired seed per scene. Every 2,000 updates we score validation LPIPS against prespecified targets of 0.24/0.23/0.44 for K/G/P. NR denotes a target missed by export. Timings include setup and export and exclude diagnostic scoring. Final RTX LPIPS uses disjoint test views.
\end{minipage}
\end{table*}
\newcommand{\AblationScheduleFinding}{The 30k schedule takes 19.25 minutes to export with the released kernels and 12.09 minutes with the fused kernels. The 24k schedule takes 15.52 minutes to export with the released kernels and 9.45 minutes with the fused kernels. Both implementations reach the target in all six scene--schedule pairs. The fused kernels take less wall time in every pair.}

\begin{figure*}[!t]
\centering\includegraphics[width=.94\textwidth]{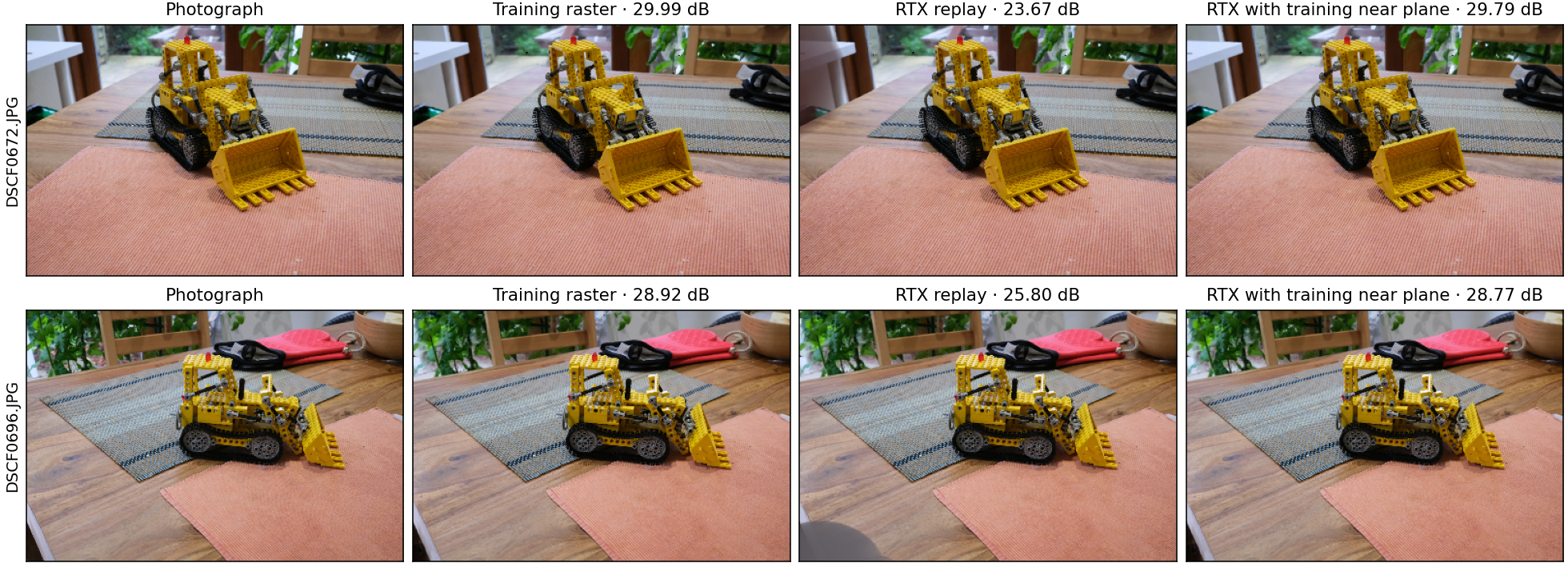}
\caption{Near-camera visibility in two held-out Kitchen views. Each row shows the photograph, the training raster, and CPU replays of the original and corrected RTX paths. The original replay shows a dark foreground patch at lower left. Applying the training near-plane rule removes it. PSNR is measured on the displayed grid, which samples every fourth pixel along each axis.}
\Description{Two photographs of a toy bulldozer are compared to three rendering configurations. A dark triangular foreground occluder is visible in the original RTX replay and disappears with the near-plane correction.}
\label{fig:kitchen}
\end{figure*}

\paragraph{Training and rendering across scenes.}
\SevenSceneTraining{} These timings include differences in update count, loss, optimizer, evaluation frequency, and export. Section~\ref{sec:training} isolates the kernels at a fixed checkpoint. Table~\ref{tab:ablation}C tests both kernel variants under both schedules from the same initialization per scene. On Kitchen, Garden, and Playroom we alternate held-out views between validation and test, starting with validation. Before training, we add 0.05 to released Power Foam's archived mean validation LPIPS for each scene and round up to the nearest 0.01. Every 2,000 updates we evaluate the training rasterizer and report the first time its validation LPIPS meets or falls below that target. The RTX renderer scores the final test views. \AblationScheduleFinding

For both Power Foam variants we score the same frames used to time rendering. The benchmarks use moving cameras and prepared scene data and include per-view appearance and output copy. For 3DGRT we build the BVH and cache poses and camera-space rays on the GPU before timing. After one warm-up sweep over the held-out views, CUDA events time five sweeps including the ray transform, tracing, and RGB output. \SevenSceneRendering{}

\paragraph{Quality, speed and memory.}
FlashVoro takes less time to train, renders faster and achieves lower LPIPS than released Power Foam on all 11 scenes. VoroTracing achieves lower LPIPS than FlashVoro on nine of them. Among the five methods with results on all 11 scenes, 3DGS and FlashVoro define the frontier for mean SSIM and FPS (Figure~\ref{fig:pareto}). Across all six metrics in Table~\ref{tab:overall}, all six methods are nondominated outdoors and on Deep Blending. Outdoors, FlashVoro delivers 764 FPS at 0.267 LPIPS, compared with 122 FPS at 0.210 for 3DGS and 67 FPS at 0.225 for 3DGRT.

Table~\ref{tab:overall} reports peak live PyTorch allocation during 100 training updates after 20 warm-up updates from each final checkpoint. The largest scene peak in each group is 32.8--33.5\% lower for FlashVoro than for released Power Foam. We separately sampled the trainer process with NVML throughout the original training command, including allocator reserves and allocations outside PyTorch. The corresponding group maxima for FlashVoro and Power Foam were 23.26 and 23.60\,GiB indoors, 26.82 and 26.47 outdoors, 22.94 and 23.45 on Deep Blending, and 26.96 and 26.29 on Tanks and Temples. FlashVoro used less live tensor memory in all four groups, while its full-run process peak was lower in two.

\paragraph{Scaling with texture sites.}
On Garden, with eight lobes per site, increasing the cell count from 300,000 to 1.2 million increased the backward time saved over the released code from 8.71 to 34.73\,ms. Against the stronger native-layout compiler baseline, the full Garden backward saved 8.53\,ms over 9.6 million sites, or 0.888\,ms per million. Applying this coefficient without refitting to Kitchen's four million sites predicts 3.55\,ms saved, compared with 3.57\,ms measured. The estimated whole-step DRAM traffic saved per site was 1.60\,kB on Kitchen and 1.71\,kB on Garden. These rates apply to the tested eight-lobe workloads on this GPU. Projection and rasterization costs also vary with camera coverage.

\subsection{Qualitative analysis}
\paragraph{Near-camera visibility.}
The training raster rejects cells whose centers fall behind its near plane. The original RTX path can shade those cells, occluding the foreground in two Kitchen views (Figure~\ref{fig:kitchen}). In a separate seven-scene experiment before the traversal correction, applying the training depth rule during both ray initialization and shading raised mean Kitchen PSNR by 0.261\,dB at fixed weights. Across the seven scenes the mean PSNR deficit relative to released Power Foam fell from 0.079 to 0.041\,dB, while throughput changed from 794.6 to 792.8 FPS.

\begin{figure*}[!t]
\centering\includegraphics[width=\textwidth]{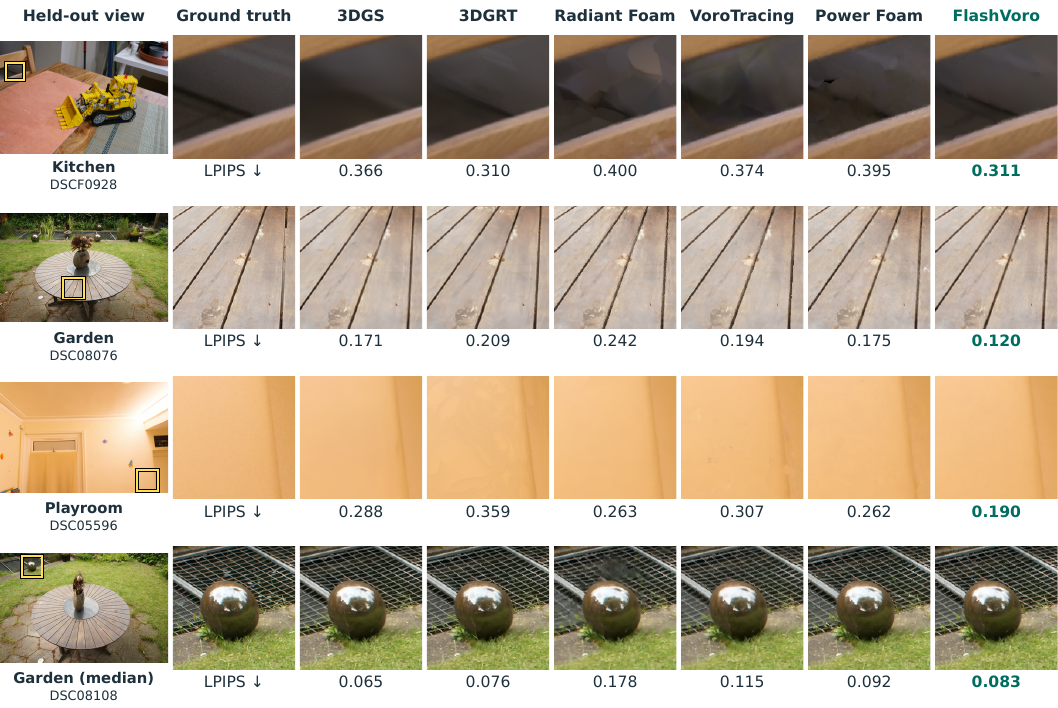}
\caption{Held-out $160\times160$ crops from the boxes on the photographs. Lower LPIPS indicates a closer match. The first three rows show, for each scene, the patch where FlashVoro has its largest LPIPS advantage over the best of 3DGS, Radiant Foam, VoroTracing, and Power Foam. The last row shows the Garden patch nearest the median margin after adding 3DGRT as a fifth baseline.}
\Description{Each row shows a marked photograph and aligned method crops with their LPIPS scores. The first three rows show shadows between wooden rails in Kitchen, tabletop grain in Garden, and shading on a wall in Playroom. In the last Garden row the best baseline has lower LPIPS than FlashVoro.}
\label{fig:patch-comparison}
\end{figure*}

\paragraph{Comparison with the baselines.}
We score patches from the archived Kitchen, Garden, and Playroom checkpoints used in the original nine-scene comparison. A centered grid of nonoverlapping $160\times160$ patches covers each held-out view at evaluation resolution. We omit partial tiles at the borders and compute VGG LPIPS against the photograph on 8-bit RGB. We define the margin as the lowest baseline LPIPS minus FlashVoro's LPIPS. Against the original four baselines, the margin is at least 0.020 on 28 of 1,890 Kitchen patches, 35 of 960 Garden patches, and 44 of 1,015 Playroom patches. These 107 of 3,865 patches (2.8\%) occur in 46 of the 88 views. Over full views, 3DGS has lower mean LPIPS than FlashVoro in each scene.

In the first three rows of Figure~\ref{fig:patch-comparison}, FlashVoro preserves the diagonal seam between the wooden rails in Kitchen. The seam fades in 3DGS, while Radiant Foam breaks the shadow into facets. The methods resolve the gaps between the Garden tabletop planks. The finer diagonal grain on the middle plank is clearer in FlashVoro than in 3DGS. In Playroom, VoroTracing produces angular marks on the wall beside a faint vertical shadow. FlashVoro preserves the smooth shading there, though it loses some of the photographic grain.

Across the grid, FlashVoro scores at least 0.020 below all five baselines on 98 of 3,865 patches. The last row shows the Garden patch nearest the median margin against the best of the five baselines. Here FlashVoro scores 0.083, compared with 0.065 for the best baseline.

\paragraph{Use of generative AI.}
We used OpenAI Codex to help implement and debug kernels, schedule benchmarks, analyze outputs, prepare figures and tables, and draft and revise the manuscript. Timings and image scores come from instrumented runs. The experiments describe the checks on checkpoint and camera pairings, gradients, and rendered images.

\section{Limitations}
\paragraph{Outdoor reconstruction quality.}
On each of the three Mip-NeRF 360 outdoor scenes (Bicycle, Garden, and Stump), all four Voronoi-based methods achieved lower PSNR and SSIM and higher LPIPS than 3DGS. FlashVoro averaged 0.267 LPIPS across these scenes, compared with 0.210 for 3DGS (Table~\ref{tab:overall}). For the 24 held-out Garden views, we subtracted each nonoverlapping $4\times4$ block's mean RGB from its pixels in both the renderings and the reference photographs. With the 0.03 transmittance cutoff used for Table~\ref{tab:overall}, ray-traced 3DGRT closed 41.9\% of FlashVoro's excess mean squared error over 3DGS on these residuals (95\% paired-camera bootstrap interval, 32.2--49.4\%). The ordering depends on the scene. On Truck from Tanks and Temples, FlashVoro achieved lower LPIPS than 3DGS (0.160 versus 0.182). The methods differ in both representation and training schedule, leaving the source of the outdoor quality gap open.

\paragraph{Visibility at deployment.}
FlashVoro fits a scene by rasterization and displays it by ray tracing. On the same final weights and test cameras of the 24k schedule in Table~\ref{tab:ablation}C, switching renderers raised mean LPIPS from 0.146 to 0.153 on Garden and lowered it from 0.351 to 0.344 on Playroom. An eye-cell start removes the disagreement due to ray initialization alone. It cannot restore rasterizer visibility or supply unobserved geometry along a new camera path.

\paragraph{Timing and hardware.}
The RTX timings cover successive views of a prepared scene on one NVIDIA GPU. Scene loading and BVH construction add to the time before the first frame. The controlled training comparison pairs one seed per scene across four configurations on three scenes, leaving variation across seeds unmeasured. Densification, loss implementation, optimizer, and export change together between schedules. Panel C therefore measures their combined effect, and a target crossing can occur between the 2,000-update validation measurements.

\section{Future Work}
On Bicycle, Garden, and Stump, varying cell density and the number of texture sites per cell independently would test whether outdoor reconstruction benefits more from finer geometry or richer appearance. Our close-camera test applied both entry rules to the same sampled rays. An automatic policy could select eye entry only where it is needed. Its GPU frame time and worst-pixel error on a moving close-up path remain open. Separating BVH build scratch space from persistent rendering allocations would extend the measurement of packed appearance storage.

\section{Conclusion}
Computing lobe derivatives at each texture site and accumulating shared geometry gradients within each cell shortens training even at a fixed update budget. On Kitchen, Garden, and Playroom, the released 30k schedule takes 19.25 minutes on average through export with the released kernels and 12.09 minutes with the fused kernels. At inference, preparing geometry once and delaying neighbor fetches reduce the cost of the same walk from the eye. Starting that same walk with an RTX sphere query saves a further 0.373\,ms on Kitchen and Garden. Near the camera, filtering spheres can change which surface is visible.

Across 11 scenes, VoroTracing and released Power Foam take $3.59\times$ and $2.74\times$ as long to train as FlashVoro. FlashVoro renders at $1.41\times$ VoroTracing's native frame rate and $5.41\times$ Power Foam's. These comparisons include each method's training schedule and native renderer. The lower late-training tensor allocation does not guarantee a lower whole-process peak. On outdoor scenes the speed comes with a quality trade-off. 3DGS achieves lower LPIPS on all three Mip-NeRF 360 outdoor scenes. Varying cell density independently of texture resolution would help distinguish the geometric and appearance contributions to this gap.


\end{document}